\documentclass[letterpaper]{article}
\usepackage{aaai2027}
\nocopyright
\usepackage[hyphens]{url}
\usepackage{graphicx}
\usepackage{natbib}
\usepackage{caption}
\usepackage{algorithm}
\usepackage{algorithmic}
\usepackage{booktabs}
\usepackage{amsmath}
\usepackage{tikz}
\usetikzlibrary{positioning,arrows.meta}

\newcommand{\fw}{\textsc{LabEvolve}}
\newcommand{\bench}{\textsc{QCompileBench}}

\title{\fw{}: Evidence-Driven Program Evolution for Quantum \\Circuit Compilation}

\author{
    Jinghong Hu\textsuperscript{\rm 1},
    Krishna Upadhyay\textsuperscript{\rm 2},
    Umar Farooq\textsuperscript{\rm 2},
    A.B. Siddique\textsuperscript{\rm 1}
}
\affiliations{
    \textsuperscript{\rm 1}University of Kentucky\\
    \textsuperscript{\rm 2}Louisiana State University
}

\begin{document}

\maketitle

\begin{abstract}
Many engineering problems, such as quantum circuit compilation, require a program that solves unseen instances within a time limit. 
Program evolution with large language models (LLMs) can find such programs, but most existing frameworks have three limitations. 
First, they choose edits based on evaluation results, without measuring why a program falls short. 
Second, they keep new programs with higher mean scores even when the difference is not statistically significant. 
Third, they keep the same search strategy when progress stalls. 
We present \fw{}, an evidence-driven framework organized like a research laboratory with three roles that base their decisions on diagnostic measurements and statistical tests.
An LLM director plans next steps from measurements of the best programs. 
LLM researchers implement each idea and test it in their own experiments. 
A rule-based controller replaces a program only with one that passes a paired statistical test. 
When search stalls, the controller starts a paradigm round restricted to new algorithm types. 
It then runs a recombination round to try combining programs that perform well on different instances. 
To rigorously evaluate \fw{}, we introduce \bench{}, a benchmark of 3,168 quantum compilation instances with verifiers, fixed train, validation, and test splits, reference results from classical tools, and an equal-cost protocol. 
We compare \fw{} with strong baselines, such as ShinkaEvolve, GEPA, and AIRA-dojo, on four \bench{} tasks and two classical tasks at equal cost. 
\fw{} achieves the lowest mean test loss on four of the six tasks, with a statistically significant gain on three, and ranks second on the other two.
It also obtains the largest reduction in test loss per submitted program on all six tasks.
On online bin packing, \fw{} reduces test loss by 58.7\% relative to the start program, nearly twice the 30.1\% reduction of the second-best framework, ShinkaEvolve.

\end{abstract}

\section{Introduction}

Many engineering optimization problems rely on heuristic algorithms, such as qubit routers in quantum compilers, reversible logic synthesis passes, online bin packing policies, and local search for vehicle routing. 
Such a heuristic is designed once and then run under a time limit on many unseen instances. 
Designing a good heuristic requires domain expertise. 
Quantum circuit compilation is one such problem. 
A quantum compiler turns a high-level description, such as a Boolean function or a target quantum state, into a circuit of gates that the hardware can run. 
The cost of running a circuit comes mainly from two-qubit gates, T gates, and SWAP gates added during routing. 
The fewer of these gates a compiler produces, the cheaper every compiled circuit is to run.

In program evolution, a large language model (LLM) writes a heuristic algorithm as a program and improves it step by
step~\cite{romeraparedes2024funsearch,liu2024eoh,ye2024reevo,zheng2025mctsahd,novikov2025alphaevolve,sharma2025openevolve,lange2026shinka,agrawal2026gepa,toledo2025aira}.
Most existing frameworks repeat a similar loop. 
They pick a parent program, ask the model for a revised version, evaluate it,
and keep programs that score higher. 
This loop has three limitations. 
First, frameworks choose edits without measuring why a program falls short. 
What the model knows about the current program comes mainly from what the evaluator returns, such as scores, error messages, and sometimes execution traces~\cite{ye2024reevo,agrawal2026gepa}. 
The frameworks do not run experiments to check which functions use most of the running time, which instances lag, or whether searching longer or changing the random seed improves results. 
Second, a new program is usually kept whenever its mean score is higher, even when the difference is not statistically significant~\cite{jalaian2026noise,gideoni2026simple}. 
Such a gain may reflect only variation across random seeds rather than a better algorithm, and it may not be reproducible. 
Third, with few exceptions~\cite{qu2026coral}, frameworks keep the same search strategy when progress stalls. 
Some frameworks use separate islands or novelty filters to keep a population diverse, but they do not detect stagnation or switch to a different algorithm type.

\begin{figure*}[t!]
\centering
\begin{tikzpicture}[
  font=\sffamily\scriptsize,
  >={Stealth[length=4.2pt,width=3.4pt]},
  every node/.style={inner sep=0pt},
  base/.style={rounded corners=3pt, align=center, line width=0.6pt, inner sep=3.2pt},
  llm/.style={base, draw=orange!75!black, fill=orange!12},
  rule/.style={base, draw=blue!55!black, fill=blue!7},
  meas/.style={base, draw=black!45, fill=black!5},
  zone/.style={rounded corners=6pt, fill=black!2.5, draw=black!12, line width=0.5pt},
  ztitle/.style={font=\sffamily\footnotesize\bfseries, text=black!75, anchor=north west},
  lane/.style={font=\sffamily\tiny, text=black!55, anchor=south west},
  flow/.style={->, line width=0.7pt, draw=black!65},
  soft/.style={->, line width=0.6pt, draw=black!45},
  champ/.style={circle, draw=blue!55!black, fill=white, line width=0.6pt, minimum size=9pt, inner sep=0pt,
                font=\sffamily\tiny\bfseries, text=blue!55!black},
]
\fill[zone] (0,-0.55) rectangle (4.25,4.3);
\fill[zone] (4.55,-0.55) rectangle (12.85,4.3);
\fill[zone] (13.15,-0.55) rectangle (17.55,4.3);
\node[ztitle] at (0.18,4.17) {1\; Plan from evidence};
\node[ztitle] at (4.73,4.17) {2\; Develop branches in parallel};
\node[ztitle] at (13.33,4.17) {3\; Select and stop};

\node[meas, minimum width=3.65cm] (ev) at (2.125,3.04) {
  \textbf{Run report}\\[1.5pt]profiling of best programs\\[0.5pt]runtime $\cdot$ seed variance\\[0.5pt]weakest problem families};
\node[llm, minimum width=3.65cm] (dir) at (2.125,1.38) {
  \textbf{Director} \;(LLM)\\[1.5pt]examine branches\\[0.5pt]propose 6 $\rightarrow$ select 3 directions};
\node[rule, minimum width=3.65cm] (mode) at (2.125,0.05) {
  \textbf{Round type} \;(rule)\\[1.5pt]normal $\cdot$ paradigm $\cdot$ recombination};
\draw[flow] (ev) -- (dir);
\draw[flow] (mode) -- (dir);

\foreach \y/\kind/\i in {3.05/extension/1, 1.65/combination/2, 0.25/new paradigm/3} {
  \node[lane] at (5.0,\y+0.47) {branch \i\ (e.g., \kind)};
  \node[llm, minimum width=2.3cm, minimum height=0.66cm] (r\i) at (6.45,\y) {\textbf{Researcher}\\[0.5pt]{\tiny LLM + tools}};
  \node[rule, minimum width=2.1cm, minimum height=0.66cm] (g\i) at (10.0,\y) {\textbf{Paired test}\\[0.5pt]{\tiny rule}};
  \node[champ] (c\i) at (12.2,\y) {$\star$};
  \draw[flow] (r\i) -- (g\i);
  \draw[flow] (g\i) -- (c\i);
  \draw[soft] (g\i.south) to[out=-155, in=-25, looseness=0.55] (r\i.south);
}
\path (r1.east) -- node[above=1.5pt, font=\sffamily\tiny, text=black!55]{candidate} (g1.west);
\path (g1.east) -- node[above=1.5pt, font=\sffamily\tiny, text=black!55]{accept} (c1.west);
\node[font=\sffamily\tiny, text=black!55, fill=black!2.5, inner sep=1.2pt] at (8.22,2.5) {next session};

\foreach \i in {1,2,3} { \draw[flow] (dir.east) to[out=0, in=180, looseness=0.7] (r\i.west); }

\node[rule, text width=3.55cm] (arch) at (15.35,2.85) {
  \textbf{Overall best program}\\[1.5pt]lowest training + validation loss\\among branch best programs};
\node[rule, text width=3.55cm] (stop) at (15.35,0.85) {
  \textbf{Stopping rules}\\[1.5pt]branch: little improvement\\or far behind the best branch\\run: budget used up, or two\\unsuccessful paradigm\\attempts in a row};
\foreach \i in {1,2,3} { \draw[flow] (c\i.east) to[out=0, in=180, looseness=0.6] (arch.west); }
\draw[flow] (arch) -- (stop);

\draw[flow, rounded corners=5pt] (stop.south) -- (15.35,-0.85) -- (2.125,-0.85) -- (mode.south);
\node[font=\sffamily\tiny, text=black!60, fill=white, inner sep=1.5pt] at (8.7,-0.85)
  {all branches stopped $\rightarrow$ plan again};

\begin{scope}[every node/.style={font=\sffamily\tiny, text=black!65}]
  \node[draw=orange!75!black, fill=orange!12, rounded corners=1.5pt, minimum width=0.32cm, minimum height=0.2cm]
    (k1) at (0.36,-1.22) {};
  \node[right=3pt of k1, anchor=west] (t1) {LLM};
  \node[draw=blue!55!black, fill=blue!7, rounded corners=1.5pt, minimum width=0.32cm, minimum height=0.2cm,
        right=12pt of t1] (k2) {};
  \node[right=3pt of k2, anchor=west] (t2) {rule-based (no LLM)};
  \node[draw=black!45, fill=black!5, rounded corners=1.5pt, minimum width=0.32cm, minimum height=0.2cm,
        right=12pt of t2] (k3) {};
  \node[right=3pt of k3, anchor=west] (t3) {report written by the controller};
  \node[champ, minimum size=7pt, right=12pt of t3] (k4) {$\star$};
  \node[right=3pt of k4, anchor=west] (t4) {branch best program};
\end{scope}
\end{tikzpicture}
\caption{Overview of \fw{} (the terms are defined in the Proposed Framework section). (1)~The controller sets the round type (normal, paradigm, or recombination) and profiles the best programs, and the director plans research directions from the resulting run report. (2)~Researchers develop the directions in parallel branches. A new program replaces its branch's best program only if it passes the paired statistical test. (3)~The controller tracks the overall best program and stops branches. When all branches stop, the next round begins.}
\label{fig:framework}
\end{figure*}
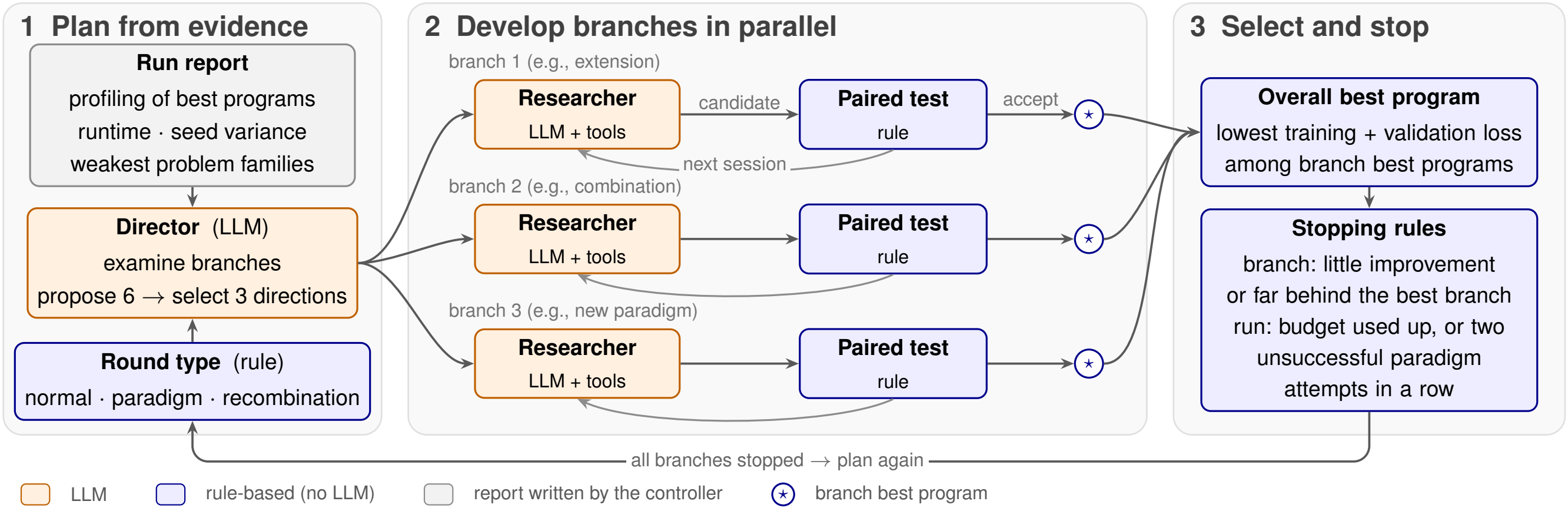

To address these limitations, we present \fw{}, an evidence-driven framework that uses diagnostic measurements and statistical tests to decide what to try next, which programs to keep, and when to change the search strategy.
It works like a research laboratory with three roles: director, researchers, and controller.
Figure~\ref{fig:framework} provides an overview of the proposed framework.
An LLM director plans directions to try. 
Tool-using LLM researchers each implement and test one direction, while a rule-based controller schedules work, runs statistical tests, and decides when to stop. 
Before each planning step, the controller profiles the current best programs. 
It measures which functions use most of the running time, how much results vary across random seeds, and which kinds of instances lag. 
Researchers read and modify code, run their experiments, and test their programs on training instances before submitting them. 
The controller compares each submitted program with the program it would replace on every training and validation instance, and accepts the new program only if it passes a paired statistical test.
When search stalls, the controller starts a paradigm round in which the director can propose only new algorithm types. 
In the following recombination round, the controller shows on which instances each new program beats the current best program, so the director may propose ways to combine them.

To rigorously evaluate \fw{}, we introduce \bench{}, a benchmark of 3,168 quantum compilation instances in four categories: stabilizer-state preparation, oracle compilation, qubit routing, and general state preparation.
It provides fixed train, validation, and test splits, a verifier for each category, and reference results from classical tools.
Existing quantum compilation benchmarks are not designed for program evolution.
MQT Bench and Benchpress provide circuit collections for evaluating compilers~\cite{quetschlich2023mqtbench,nation2025benchpress}, QUEKO and QUBIKOS provide routing instances with known optimal costs~\cite{tan2021queko,ping2025qubikos}, and StabilizerBench and QCircuitBench test whether LLMs can synthesize error-correction circuits or design quantum algorithm circuits~\cite{paz2026stabilizerbench,yang2025qcircuitbench}.
These benchmarks either test existing compilers or ask for one circuit at a time, whereas program evolution develops a compilation program on some instances and tests it on unseen ones.
In addition, program evolution frameworks are usually evaluated with different models, budgets, and tasks, making their results hard to compare.
\bench{} therefore includes an equal-cost protocol in which every framework uses the same model, evaluator, and start program, which the model writes before the search begins.
Additionally, each framework gets the same budget of 30M cost units per task, where an input token costs one unit and an output token costs four.

Under this protocol, we compare \fw{} with ShinkaEvolve, GEPA, and AIRA-dojo on four \bench{} tasks and two classical tasks, online bin packing~(OBP) and the traveling salesperson problem~(TSP).
We score each program by its mean loss on held-out test instances, where the loss is based on the cost of each output, such as the gate count, the number of bins, or the tour length (lower is better). 
In our evaluations, \fw{} achieved the lowest mean test loss on four of the six tasks. 
On three of these tasks, stabilizer-state preparation, OBP, and TSP, it significantly outperformed all three competing frameworks. 
On OBP, it reduced test loss by 58.7\% relative to the start program, versus 30.1\% for ShinkaEvolve, the next best framework, and used only 0.117\% more bins than the lower bound. 
GEPA performs better on the qubit routing task and is statistically tied with \fw{} on general state preparation. 
\fw{} also submitted the fewest candidates on every task, where a candidate is a distinct program submitted for acceptance that does not fail on any instance.
In particular, \fw{} achieves the largest reduction in test loss per candidate, 1.1 to 5.6 times that of the next-best framework.

This work makes the following contributions:
\begin{itemize}
\item We develop \fw{}, an evidence-driven program evolution framework that measures why a program falls short, accepts a new program only if it passes a paired statistical test, and starts paradigm and recombination rounds that change the search strategy when progress stalls.
\item We introduce \bench{}, a benchmark of 3,168 quantum compilation instances with fixed splits, verifiers, reference results from classical tools, and an equal-cost evaluation protocol.
\end{itemize}

\section{Proposed Framework: \fw{}}

\fw{} searches for a program that has the lowest mean loss over instances and runs within a per-instance time limit. It develops several research
directions in parallel, each on its own branch. A branch keeps its current best program and a short text description of that program's
algorithm. We call a type of algorithm a paradigm. A new branch extends the best program of one branch (an extension branch), combines the best programs of two or more branches (a combination branch), or starts a new paradigm (a new-paradigm branch). The search proceeds in rounds. In each round, the director plans, and three new branches start from the directions it selects; the next round begins when all branches have stopped. Initialization counts as the first round. When the run
ends, \fw{} returns the overall best program, which has the lowest mean loss on training and validation instances among the best programs of all branches. All rules and thresholds are the same on all six tasks. Algorithm~\ref{alg:controller} shows the main loop of the controller.

\paragraph{Roles.} The controller is a rule-based program that does not use an LLM. It starts and stops branches, evaluates and profiles programs, runs the paired tests, chooses the round type, and tracks the budget. The director is an LLM that proposes and selects research directions. A researcher is an LLM that uses tools. In a session, it works on one branch and may produce a new program for that branch. The director and the researchers use the same LLM.

\paragraph{Initialization.} The start-program branch starts from the shared start program, and a researcher writes its algorithm description. The director proposes two paradigms that differ from the algorithm of the start program. For each paradigm, the controller asks the LLM for four complete programs, each written in a single LLM call without tools. Of the programs that fail on no instance, the best one starts a new-paradigm branch. The start-program branch and the two new-paradigm branches then run in parallel.

\paragraph{Researcher Sessions.} Each session receives the direction, the branch's algorithm description, the code of the branch's best program, notes from earlier sessions on the
branch, summaries of that program's training results and runtimes, and the latest run report (described under Profiling and Planning below). Researchers have tools to read and edit code, run Python experiments in a sandbox, compare a program with the branch's best program on training instances, and submit a program. A session may use at most 20 tool calls (30 for the first program of a new branch). Researchers usually run experiments before editing code (838 to 1,067 experiments per search run). A submitted program first goes through a pre-check, which runs it once on all training instances. It must fail on no instance and keep its slowest runtime within $0.97\times$ the time limit (the safety margin used throughout search); for the first program of a new branch, up to two timeouts are allowed instead. Two more runs with the same seed on the largest training instances then check that its outputs are reproducible. If a program fails the pre-check, the researcher gets a few extra tool calls to fix it. This can happen at most twice. A program that passes goes to the paired test. The only exception is the first program of a new branch: it has no earlier program to compare with and becomes the branch's best program directly. 

\paragraph{Paired Statistical Test.} The controller evaluates each program that goes to the paired test on all training and validation instances and compares it with the branch's best program on each instance. Instance $i$ has difference $d_i = \ell_i(\text{best}) - \ell_i(\text{new})$, so a positive value means the new program has the lower loss. If only the new program fails on the instance, $d_i = -\log 3$; if only the best program fails, $d_i = \log 3$; if both fail, $d_i = 0$. The 5\% of instances with the largest $|d_i|$ are run again for both programs with a second random seed, and the two differences are averaged. Each $d_i$ is then clipped to $[-0.5, 0.5]$, so no single instance can decide acceptance. Let $z$ be
the mean difference $\bar{d}$ divided by its standard error. The controller accepts the new program if it meets one of four conditions:
(1)~$\bar{d} \ge -\log 0.997$ (about 0.3\% lower cost), $z \ge 2$, and no higher mean loss on validation instances;
(2)~$\bar{d} \ge -\log 0.999$ (about 0.1\% lower cost), $z \ge 3$, no higher mean loss on validation instances, and at most 5\% longer mean runtime;
(3)~$\bar{d} \ge -\log 1.001$ (at most about 0.1\% higher cost), at least 10\% shorter mean runtime, and no longer slowest runtime;
(4)~fewer failed instances and $\bar{d} \ge 0$, both on all instances and on validation instances.
Instances are grouped into problem families, such as generalized bicycle codes in \bench{}~A or dense states in \bench{}~D. Every condition also requires that the new program is not worse by more than about 2\% with $z < -2$ on any problem family, fails on no more instances than the branch's best program, and keeps its slowest runtime within the $0.97\times$ margin or within the best program's slowest runtime. A session is accepted if its program passes this test.

\begin{algorithm}[t!]
\caption{Main loop of the \fw{} controller. Steps marked (LLM) call the LLM.}
\label{alg:controller}
\small
\begin{algorithmic}[1]
\STATE $B \leftarrow$ \{start-program branch\} $\cup$ \{best of 4 programs written in single calls for each of 2 paradigms\} \hfill (LLM)
\WHILE{budget remains and the run has not stopped early}
  \WHILE{$B$ has active branches}
    \FOR{each active branch $b$ in parallel}
      \STATE $c \leftarrow$ run one researcher session on $b$ \hfill (LLM, tools)
      \IF{$c$ passes the pre-check and the paired test}
        \STATE best($b$) $\leftarrow c$; update the overall best program
      \ENDIF
      \STATE if a stopping rule holds for $b$: stop $b$
    \ENDFOR
  \ENDWHILE
  \STATE choose round type from the loss reduction of past rounds: normal / paradigm / recombination
  \STATE profile the best programs of the top 3 branches; write run report
  \STATE director: examine branches, propose 6 directions, select 3 \hfill (LLM)
  \STATE add 3 new branches with their first programs \hfill (LLM)
\ENDWHILE
\STATE \textbf{return} the overall best program
\end{algorithmic}
\end{algorithm}

\paragraph{Stopping Branches.} The next two rules do not apply during the first 3 sessions of a branch (5 for new-paradigm branches). The three initialization branches and new-paradigm branches stop if their loss improved by less than 1.5\% in total over their last three sessions, not counting sessions accepted under condition~(3), or if they trail the best branch by over 50\%. Extension and combination branches stop after three sessions in a row without an accepted program, or if they trail the best branch by over 10\%. A third rule applies from the third session, even during this protection: an initialization or new-paradigm branch stops when it trails the best other branch, cannot catch up within three sessions at its average improvement over recent sessions, and has complementarity under 0.5\% with it.
Complementarity is the loss reduction from taking the better of the two programs' results on each instance; it roughly estimates how much combining the two programs could reduce the loss.

\paragraph{Profiling and Planning.} Once all branches stop, the controller profiles the best programs of the three
best branches and writes the results into a run report. On 30 training instances, it records how often each function is called, how long it runs, and what fraction of the time limit the program uses. It also measures how much the loss varies across four random seeds and how far each program is behind the best result of any branch on each problem family. Finally, it halves and doubles the constants that control how much work a program does and records how the loss changes. When a measurement crosses a fixed threshold, the report lists a possible improvement with an estimated loss reduction. For example, if a program uses only half of the time limit, the report suggests using the idle time. Other suggestions include keeping the best of several runs with different random seeds, doing more work with the same algorithm, and improving problem families on which the program trails another branch. The director reads the report and uses up to 10 tool calls to examine the branches' code and results. It then proposes six directions (extensions, combinations, or new paradigms) and estimates the loss reduction each direction would bring. It selects three (at most two built on the same branch). In normal and recombination rounds, researchers write the first program of each new branch.

\paragraph{Paradigm and Recombination Rounds.} In a normal round, the director may propose any type of direction. At the end of each round, the controller records the mean training and validation loss of the overall best program. If a round reduced this loss by less than 0.005 (an absolute change in mean loss), the next round is a paradigm round. All six proposed directions must then be new paradigms, and each of the three selected ones starts from the best of four programs written in single calls, as at initialization. In the following recombination round,
the controller tells the director on which instances each new-paradigm branch beats the overall best program and the complementarity of each such branch with the overall best program, so the director can propose combinations. If the two rounds together reduce the loss by less than 0.005, they count as an unsuccessful paradigm attempt. Two unsuccessful paradigm attempts in a row end the search early; otherwise the search runs until the budget is used up.

\paragraph{Information Access.} Researchers read training and validation instances only through functions that \fw{} provides. They cannot open instance files directly or view the test set, reference results, or the records of other search runs. The director and the researchers have only general-purpose tools for code and experiments, and no quantum compilers or other task-specific solvers. Evolved programs are standalone Python scripts using only NumPy and the standard
library; for routing, they may also use a small library of helper functions for coupling graphs and gate ordering that contains no routing logic.

\section{The \bench{} Benchmark}

\bench{} is a benchmark of quantum circuit compilation problems for automated algorithm design methods such as LLM program evolution. 

\paragraph{Task Categories and Verification.} Category A (stabilizer-state preparation, 504 instances) asks for a circuit that prepares the logical zero state of a CSS or other stabilizer code, or a given stabilizer state. Its cost is the number of two-qubit gates under all-to-all, linear, or grid connectivity, depending on the variant. Category B (oracle compilation, 529 instances) asks for a clean bit-flip or phase oracle for a Boolean function. Depending on the variant, its cost is the T count (with measurement-based uncomputation), the Toffoli count, the CX (CNOT) count, or the Toffoli count under a limit on the number of qubits. Category C (qubit routing, 1,605 instances) asks for a routed version of a circuit on a coupling graph. Depending on the variant, its cost is the number of SWAP gates or the two-qubit depth. Category D (general state preparation, 530 instances) asks for a circuit that prepares a given target state without extra qubits. Depending on the variant, its cost is the CX count, the two-qubit depth under linear connectivity, or the CX count at 0.99 fidelity. An output counts as valid only if the verifier of its category confirms that it is correct. The verifier recomputes each cost instead of using the value reported by the program, and inconclusive checks count as failures.

\paragraph{Dataset Splits, Reference Results, and Deduplication.} 
Instances are curated either from parameterized problem families, such as families of codes, or from public repositories~\cite{quetschlich2023mqtbench,tan2021queko,ping2025qubikos,sawaya2024hamlib,amaru2015epfl,hoos2000satlib}. They are divided into fixed training, validation, in-distribution test, and out-of-distribution test splits, plus a small split for quick checks. The reference result of an instance is the best verified output among all compiler runs on it (roughly 71,000 single-core 60 s runs of 245 compiler configurations in total). It need not be optimal. We remove duplicates, so each distinct problem is counted once.

\section{Experimental Setup}

\begin{table}[t]
\centering
\small
\setlength{\tabcolsep}{3pt}
\begin{tabular}{@{}lrrrl@{}}
\toprule
Task (cost) & Train & Val & Test & Limit \\
\midrule
A: stabilizer states (2-qubit gates) & 63 & 54 & 41 & 5 s \\
B: oracle compilation (T count) & 84 & 77 & 48 & 5 s \\
C: qubit routing (SWAP gates) & 180 & 180 & 120 & 2 s \\
D: general state prep.\ (CX) & 123 & 122 & 75 & 5 s \\
OBP: bin packing (excess bins) & 48 & 48 & 300 & 1 ms/item \\
TSP: traveling salesperson (length) & 24 & 24 & 150 & 5 ms/node \\
\bottomrule
\end{tabular}
\caption{The six evaluation tasks with the sizes of their training, validation, and test sets and their time limits (per instance for A to D; for OBP and TSP, 1 ms per item and 5 ms per node of the instance). A to D are the four \bench{} tasks, and the cost each task minimizes is in parentheses.}
\label{tab:tasks}
\end{table}

\paragraph{Evaluation Tasks.} Table~\ref{tab:tasks} lists the six tasks. The four \bench{} tasks (A to D) each use one variant of the category with the same letter.
Together they use 1,167 instances from \bench{}'s training and validation splits, which each task divides into training, validation, and test sets that cover the same families and size ranges. \bench{}'s other splits are not used. In \bench{}~A, programs build Clifford circuits that prepare the logical zero state $|0\rangle_L$ without extra qubits for bivariate and generalized bicycle codes \citep{bravyi2024bb}, random CSS codes, color codes, rotated surface codes, and quantum Reed--Muller codes (16 to 198 qubits) under all-to-all connectivity; the cost is the number of two-qubit gates. In \bench{}~C, programs route QAOA and Trotter circuits (8 to 64 qubits) on linear, ring, grid, heavy-hex, and random sparse coupling graphs, may reorder gates that commute, and minimize the number of SWAP gates.
In \bench{}~D, programs minimize the CX count for preparing Haar-random dense states (3 to 8 qubits), sparse states (8 to 30 qubits), and Dicke
and W states. For the combinatorial tasks, OBP follows the FunSearch setup \citep{romeraparedes2024funsearch}: item sizes are drawn from a Weibull distribution that is not shown to the frameworks, each instance has 1,000, 2,000, 5,000, or 10,000 items, and the bin capacity is 100, 300, or 500. The cost is the number of bins above the standard lower bound (the total item size divided by the capacity, rounded up). TSP follows the setup of EoH, ReEvo, and MCTS-AHD, in which a program builds a tour one node at a time, on uniformly random instances with 200, 500, and 1,000 nodes; its test set is the first 50 instances of each size from MCTS-AHD \citep{zheng2025mctsahd}, and the cost is the tour length. In both setups, a program may keep information across the steps of one instance, and the time limit applies to the whole instance. OBP policies can therefore adapt to the items seen so far, and all TSP programs (including the start program) improve full tours with local search. For this reason, our results cannot be compared directly with published OBP and TSP construction heuristics. The loss of an instance is $\log(\text{cost} + 1)$ on the \bench{} tasks and OBP, and $\log(\text{length})$ on TSP (natural logarithm).

\paragraph{Competing Frameworks.} We compare \fw{} with three recent program evolution frameworks and run each with its default settings. ShinkaEvolve keeps two populations (islands) and an archive of 40 programs, and asks the LLM for small edits, full rewrites, or crossovers of two programs. It returns the program with the best mean training score. We run GEPA in its general mode for optimizing any text or code. It asks the LLM to analyze the results on 3 training instances at a time and to propose a revision. Parents are chosen among programs that are best on at least one validation instance (its Pareto front), and a new program is kept only if it scores strictly higher on those 3 instances. GEPA returns the program with the best mean validation score. AIRA-dojo runs Monte Carlo tree search that creates five new programs per expanded node with AIRA's draft, improve, and debug operators. It returns the program with the best validation score. \fw{} returns the program with the lowest mean loss on training and validation instances. All frameworks start from the same start
program, get the same task description, and see only training and validation instances during search.

\paragraph{LLM and Budget.} All frameworks use \texttt{gpt-6.1-sol} for every LLM call with high reasoning effort. We count the cost units of every LLM call (input tokens plus $4\times$ output tokens) in the same way for all frameworks; a fixed overhead that the LLM service adds to each call is not counted. Each framework receives 30M cost units per task. The shared start program was chosen from a few programs that the LLM wrote in single calls. Writing them used 0.38M to 0.66M cost units per task, and this amount was deducted from every framework's budget.
No framework sees how much budget remains; each search runs until the budget is used up or the framework stops by its own rule, and then returns its
best program under its selection rule. On TSP, \fw{} stopped early at 20.1M cost units after two unsuccessful paradigm attempts in a row.

\paragraph{Evaluation Protocol.} Each program being timed runs alone on a dedicated physical CPU core.
During search, an instance counts as solved only if the output is verified and the program finishes within $0.97\times$ the time limit. A failed instance receives a fixed loss larger than any valid result. As a result, a program with fewer failed instances always ranks higher, both during search and at test, and programs with the same number of failures are ranked by mean loss. Each final program runs once on the held-out test set at the full time limit.
Test instances that timed out were run again, one at a time, on the same core. After this, no final program failed on any test instance, and the maximum runtime was $0.96\times$ the limit. 

\paragraph{Metrics.} Test gain is defined as $1 - \bar{\ell}/\bar{\ell}_{\text{start}}$, where $\bar{\ell}$ and $\bar{\ell}_{\text{start}}$ are the mean test losses of the program and of the start program. We report it in percent; higher is better. To compare \fw{} with another framework on the same test instances, we take the other framework's loss minus \fw{}'s loss on each instance, so a positive value means \fw{} has the lower loss. We report the mean difference, its standard error, and the $z$-score, which is the mean divided by its standard error. We call a difference significant when $|z| \ge 2$. We also count the instances on which \fw{} wins, ties, or loses against the other framework. The reference results come from methods without LLMs: on \bench{}, the per-instance best of verified 60 s runs of existing compilers, including Qiskit, tket, MQT, mockturtle, and LightSABRE \citep{javadiabhari2024qiskit,sivarajah2021tket,wille2023qmap,soeken2018epfl,zou2024lightsabre}; on OBP, the Best Fit heuristic \citep{johnson1974binpacking}; and on TSP, the LKH solver \citep{helsgaun2000lkh}.

\paragraph{Experimental Controls.} CPU time is not capped for any framework; this includes evaluation and \fw{}'s experiments and profiling.

\section{Results}

\begin{table}[t]
\centering
\small
\setlength{\tabcolsep}{3.2pt}
\begin{tabular}{@{}lrrrrr@{}}
\toprule
Task ($n$) & \fw{} & Shinka & GEPA & AIRA & Ref. \\
\midrule
A (41) & \textbf{2.82} & 1.82 & 2.04 & 1.11 & $-2.70$ \\
B (48) & \textbf{30.10} & 29.92 & 29.66 & 27.99 & 17.65 \\
C (120) & 5.29 & 4.25 & \textbf{6.19} & 3.07 & $-3.80$ \\
D (75) & 7.41 & 6.73 & \textbf{7.55} & 3.27 & $-3.04$ \\
\addlinespace[3pt]
OBP (300) & \textbf{58.66} & 30.11 & 29.44 & 22.74 & $-119.3$ \\
TSP (150) & \textbf{0.72} & 0.58 & 0.51 & 0.37 & 0.88 \\
\bottomrule
\end{tabular}
\caption{Test gain (\%) under a 30M cost-unit budget per framework and task. Test gain is the reduction in mean test loss relative to the start program (higher is better; A to D are the \bench{} tasks, $n$ is the test-set size, bold marks the best of the four frameworks on each task, and Shinka
and AIRA stand for ShinkaEvolve and AIRA-dojo). 
Ref. is the test gain of the reference results on the same test instances (the per-instance best of 60 s compiler runs on \bench{}, Best Fit on
OBP, and LKH on TSP).}
\label{tab:main}
\end{table}

\begin{figure}[t]
\centering
\includegraphics[width=\columnwidth]{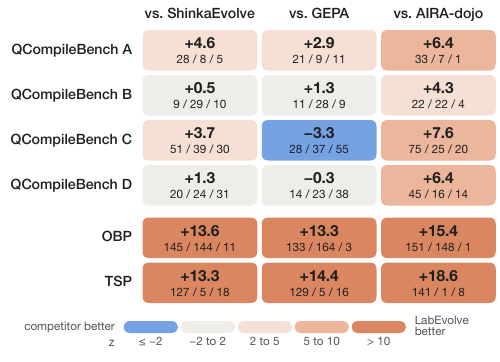}
\caption{Per-instance paired test-set comparison between \fw{} and each competing framework. Each cell shows two lines: the $z$-score of the mean per-instance loss difference (positive means \fw{} has the lower loss) and the numbers of instances on which \fw{} wins, ties, or loses. Gray cells mark non-significant differences ($|z| < 2$).}
\label{fig:pairs}
\end{figure}

\paragraph{Overall Performance.} Table~\ref{tab:main} gives test results and Figure~\ref{fig:pairs} shows per-instance paired comparisons. \fw{}
achieved the highest test gain among the four frameworks on four tasks (\bench{}~A, \bench{}~B, OBP, and TSP). On three of them
(\bench{}~A, OBP, and TSP), it significantly outperformed every competing framework ($z \ge 2.9$). \fw{}'s lead
over ShinkaEvolve and GEPA on \bench{}~B was not significant ($z = 0.5$ and 1.3), and most instances were exact ties.
\bench{}~D was a statistical tie between \fw{} and GEPA (7.41\% vs. 7.55\%, $z = -0.3$); both had higher test gains than ShinkaEvolve (6.73\%) and AIRA-dojo (3.27\%). \fw{}'s lead over ShinkaEvolve was not significant ($z = 1.3$), and its lead over AIRA-dojo was ($z = 6.4$). On \bench{}~C, \fw{} ranked
second behind GEPA (5.29\% vs. 6.19\%, $z = -3.3$, significant) and significantly ahead of ShinkaEvolve ($z = +3.7$).
\fw{} significantly beat AIRA-dojo on all six tasks ($z \ge 4.3$). Measured in the original costs, \fw{} used 0.117\% more bins than the lower bound on OBP, versus 0.469\% for the start program and 0.275\% for the next best framework (ShinkaEvolve). On TSP,
its tours were 0.45\% longer than those of LKH, versus 2.49\% for the start program and 0.85\% for the next best framework (ShinkaEvolve).

\paragraph{Comparison with Reference Results.} Every framework's final program beat the reference result on \bench{}~B (test gain 28\% to 30\% vs. 17.7\%). On \bench{}~A, C, and D, the LLM-generated start program was already better than the reference result (negative Ref. in Table~\ref{tab:main}), and
search improved it further. LKH remained slightly ahead of all evolved Python programs on TSP (test gain 0.88\% vs. 0.72\%).

\begin{figure*}[t]
\centering
\includegraphics[width=\textwidth]{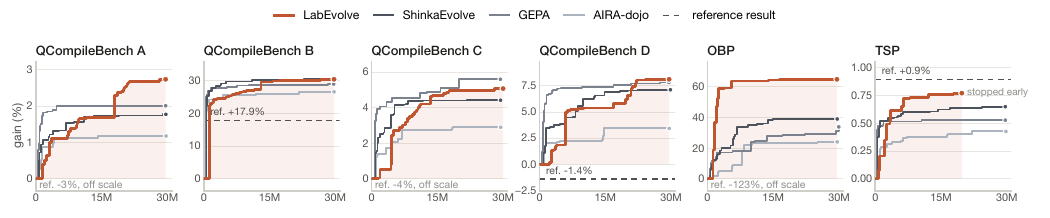}
\caption{Best gain so far (\%) over the start program as the budget is spent (0 to 30M cost units). Curves show gain on training instances for \fw{} and ShinkaEvolve, and on validation instances for GEPA and AIRA-dojo. Dashed lines mark the reference result on training instances. On TSP, \fw{} stopped early.}
\label{fig:progress}
\end{figure*}

\paragraph{Search Trajectories.} Figure~\ref{fig:progress} plots the best gain so far against the budget spent. On the \bench{} tasks, the curves of GEPA and ShinkaEvolve rose faster over the first few million cost units, while \fw{} spent its early budget on the three initialization branches. \fw{} passed them near 18M cost units on \bench{}~A and 22M on \bench{}~D, and led on OBP and TSP from early on.  If \fw{}'s curve is plotted on validation instances instead, its final order relative to GEPA and AIRA-dojo stays the same on every task.
Final gains on the plotted instances and test gains agreed closely, with the largest drop on OBP (64.9\% training gain vs. 58.7\% test gain for \fw{}; 39.0\% vs. 30.1\% for ShinkaEvolve).

\paragraph{Performance Breakdown by Problem Family.} The tie on \bench{}~D hid a difference by state type. \fw{} led on dense states (14.3\% gain vs. 11.6\% for GEPA and 9.7\%
for ShinkaEvolve), whereas GEPA (5.4\%) and ShinkaEvolve (4.6\%) led \fw{} (2.7\%) on sparse states. \fw{}'s lead on
\bench{}~A came from bicycle codes (for example, 4.0\% on generalized bicycle codes vs. at most 2.2\% for the other frameworks), while GEPA was
slightly ahead on random CSS codes.  On the routing
task (\bench{}~C), results differed by coupling graph: \fw{} led on grids and GEPA on the other graphs.

\begin{figure*}[t]
\centering
\includegraphics[width=\textwidth]{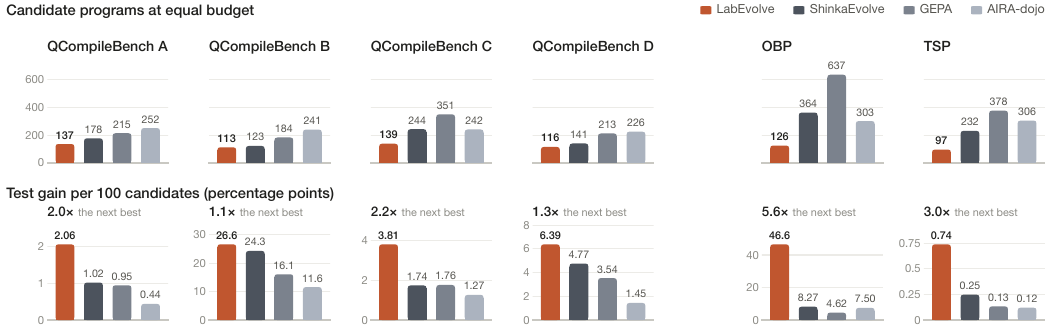}
\caption{Number of candidates and test gain per candidate under a 30M cost-unit budget. Top: number of candidates. For \fw{}, these are the programs researchers submit and the programs the LLM writes in single calls, not the intermediate programs tested inside sessions. For the other frameworks, they are all distinct evaluated programs. In both cases, only programs that do not fail on any instance count. Bottom: test gain in percentage points per 100 candidates, with \fw{}'s ratio to the next best framework.}
\label{fig:programs}
\end{figure*}

\begin{figure*}[t]
\centering
\includegraphics[width=\textwidth]{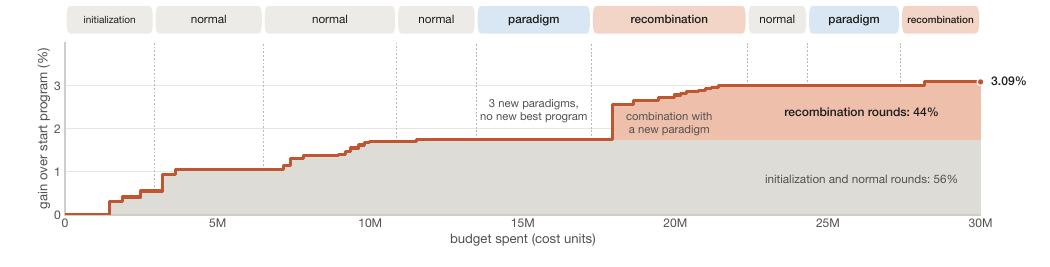}
\caption{The \fw{} run on \bench{}~A. The top bar shows the type of each round (initialization, normal, paradigm, or recombination). The curve shows how much the overall best program reduced the mean loss on training and validation instances
relative to the start program; 44\% of the reduction came from recombination rounds and 56\% from initialization and normal
rounds.}
\label{fig:run}
\end{figure*}

\paragraph{Sample Efficiency.}  \fw{} submitted the
fewest
candidates on every task (97 to 139, vs. 123 to 364 for ShinkaEvolve, 184 to 637 for GEPA, and 226 to 306 for
AIRA-dojo; Figure~\ref{fig:programs}, top). \fw{} also achieved the highest test gain per candidate on all six tasks,
1.1 to 5.6 times that of the next best framework on this measure (Figure~\ref{fig:programs}, bottom). In the competing frameworks, every distinct evaluated program counts as a candidate. By contrast, \fw{} researchers tested and discarded intermediate programs within sessions (72 to 129 distinct intermediate programs per run; including these, 191 to 264 distinct programs were evaluated per run), so they submitted fewer candidates. We do not compare wall-clock time, because runs shared machines and the response times of the LLM service varied over time.

\paragraph{Attribution of Performance Gains.} Using the run logs, we measure how much the overall best program's mean training and validation loss fell relative to the shared start program, and credit each part of this reduction to the branch that produced it. Combination branches accounted for the largest share of the loss reduction on \bench{}~A (48\%), C (84\%), and D (48\%). New-paradigm branches helped in two ways. First, on \bench{}~B and TSP, the first program of a new-paradigm branch from initialization was better than the start program and immediately replaced it as the overall best program. On \bench{}~B, that program alone accounted for 74\% of the loss reduction; on TSP, the whole branch accounted for 40\%. Second, new-paradigm branches entered later combinations. On \bench{}~C and D, the first branch that combined the three initialization branches accounted for 65\% and 42\% of the loss reduction. Branches from paradigm rounds never became the overall best program on their own, but they entered the final program through recombination rounds. Branches built on them accounted for 44\% of the loss reduction on \bench{}~A (two combination branches), 34\% on \bench{}~D (a combination branch and an extension of it), and at most 5\% elsewhere. On OBP, the start-program branch accounted for 89\% of the loss reduction.

\paragraph{Case Study: Stabilizer-State Preparation (\bench{}~A).} Figure~\ref{fig:run} traces the \bench{}~A run. After the third normal round reduced the loss by less than 0.005, the controller started a paradigm round. None of its three new-paradigm branches beat the overall best program on its own. In the next recombination round, the first program of a branch that combined one of them with two earlier branches immediately became the overall best program, and the nine sessions accepted on this branch afterward accounted for the largest share of the loss reduction in the run. The final program is the first program of a branch from the second recombination round that combined six earlier branches, four of them new-paradigm branches. It builds a preparation circuit and simplifies it by rewriting. It also runs specialized methods chosen according to the structure of the parity-check matrix (for example, ZX-calculus synthesis for sparse codes) and keeps the best circuit. 

\paragraph{When Evidence-Driven Search Helps Most.} \fw{}'s leads were largest on tasks and problem families where a good program combines several techniques: \bench{}~A, the dense states of \bench{}~D, and OBP, whose final program switches among several packing policies. On \bench{}~B and C, where we expect one kind of heuristic to matter most, the lead shrank or reversed: on B, ShinkaEvolve and GEPA were statistically tied with \fw{}, and on C, GEPA did significantly better with a simpler loop that tries many more candidates. For \bench{}~C, we hypothesize that GEPA's per-instance Pareto front keeps programs specialized for different coupling graphs more easily than \fw{}, which keeps one best program per branch.

\section{Related Work}

\paragraph{LLM Program Evolution.} FunSearch \citep{romeraparedes2024funsearch} combines an LLM with an island-based evolutionary program database. Later work includes general-purpose frameworks \citep{novikov2025alphaevolve,sharma2025openevolve,lange2026shinka}, methods for combinatorial heuristics \citep{liu2024eoh,ye2024reevo,zheng2025mctsahd,chen2026hifo}, text and code optimization \citep{agrawal2026gepa}, and research agents \citep{toledo2025aira,hambardzumyan2026aira2,virk2026swarmresearch,ahmed2026organon}. Recent work also changes the search strategy when progress stalls \citep{qu2026coral}, reuses ideas extracted from earlier programs \citep{chen2026expevolve}, and searches in several directions at once \citep{zhu2026directing}. Unlike these systems, \fw{} plans from profiling measurements of its best programs, and its researchers test each change in their own experiments before submitting it to a paired statistical test.

\paragraph{Quantum Compilation and Framework Comparisons.} Conventional methods \citep{gidney2021stim,peham2025stateprep,wille2023qmap,soeken2018epfl,meuli2019mc,plesch2011stateprep,mozafari2022dd,araujo2024lowrank,li2019sabre,zou2024lightsabre} and machine learning and LLM methods \citep{ye2026simpletes,sim2026quantumevo,fisher2026tcount,gu2026llmcircuits,ruan2026qubrio,doherty2026qusynth,zhang2025otoc} address problems such as stabilizer simulation and synthesis, logic synthesis, state preparation, and qubit routing. Existing quantum compilation benchmarks \citep{quetschlich2023mqtbench,nation2025benchpress,tan2021queko,ping2025qubikos,paz2026stabilizerbench,yang2025qcircuitbench} evaluate compilers or ask for one circuit at a time; \bench{} instead evaluates compilation programs on unseen instances. Few program evolution studies compare frameworks under the same budget; FrugalEvo \citep{chen2026frugalevo} and AgentDiscover \citep{farahbakhsh2026agentdiscover} are exceptions. 

\section{Limitations and Conclusion}

\paragraph{Limitations.} We report one search run per framework and task, so run-to-run variance was not measured; paired standard errors capture cross-instance variation only. The small differences on \bench{}~B and \bench{}~D were not statistically significant. We inferred the effects of profiling, the paired test, and the paradigm and recombination rounds from run logs, without ablation experiments.
Using one LLM for all frameworks left unused multi-LLM mechanisms such as ShinkaEvolve's automatic choice among several LLMs. The \bench{} tasks count gates in the compiled circuits; they do not measure execution on real hardware or fault-tolerant performance. The reference results on \bench{} come from 60 s compiler runs and need not be optimal. The test sets contain unseen instances from the training families, so we did not test distribution shift. 

\paragraph{Conclusion.} Under the same budget, \fw{} had the lowest mean test loss among the four frameworks on four of the six tasks, and three of these leads were significant. We also introduced \bench{}, with verifiers, reference results, fixed splits, and an equal-budget protocol for comparing frameworks. We plan to repeat each search several times, use other LLMs, and test on new instance distributions.

\bibliography{references}

\end{document}